\documentclass[11pt]{article}

\usepackage[]{acl}

\usepackage{times}
\usepackage{latexsym}

\usepackage[T1]{fontenc}

\usepackage[utf8]{inputenc}

\usepackage{microtype}

\usepackage{inconsolata}

\usepackage{graphicx}

\usepackage{booktabs}
\usepackage{multirow}
\usepackage{multicol}
\usepackage{adjustbox}
\usepackage{amsmath}
\usepackage{amssymb}

\title{Extending Instructed LLMs to Iberian Languages:\\A Systematic Study of Adaptation Methods}

\author{
 \textbf{Oscar Sainz},
 \textbf{Julen Etxaniz},
 \textbf{Joseba Fernandez de Landa},
 \textbf{Lukas Arana},
\\
 \textbf{Ekhi Azurmendi},
 \textbf{Aitor Soroa},
 \textbf{Gernan Rigau},
\\
\\HiTZ Center - Ixa, University of the Basque Country (EHU)
\\
 \small{
   \texttt{\{oscar.sainz,german.rigau\}@ehu.eus}
 }
}

\begin{document}
\maketitle
\begin{abstract}


  Despite impressive advancements in large language models (LLMs) for low-resource languages beyond English and Spanish, significant performance gaps remain, especially in generative tasks. Continual pre-training narrows this gap for a single language, but extending one model to several languages still remains a challenge. 
In this paper we systematically compare merging, sequential, and joint adaptation under full-parameter training, across three Iberian languages with different resource levels (Basque, Galician, and Catalan), four model sizes from 2B to 32B parameters, and three evaluation axes: likelihood-based benchmarks, generation, and alignment. We find that joint adaptation is the most effective method, allowing a single model to achieve on par with language-specific counterparts on likelihood-based benchmarks and even surpass them in translation tasks. Sequential adaptation comes close, with little effect of the order in which languages are introduced, whereas merging can collapse at generation, a failure that likelihood-based benchmarks largely underestimate. All methods, however, reduce alignment in languages the original model already handled well.

\end{abstract}

\section{Introduction}

The performance of Large Language Models (LLMs) on English, Chinese, and other high-resource languages has improved consistently with each new model release. Alongside these gains, research attention has shifted from traditional natural language understanding tasks toward more challenging generative and agentic tasks~\cite{liu2024agentbench, jimenez2024swebench}. As the field pushes further into these generative capabilities, however, the long-standing performance gap for low-resource languages becomes increasingly apparent. While LLMs can understand low-resource languages to a reasonable extent, their generation capabilities lag behind, often producing lexical and grammatical errors~\cite{bang-etal-2023-multitask, robinson-etal-2023-chatgpt, sainz-etal-2025-instructing}.

Building LLMs from scratch for low-resource languages is rarely practical. The available training data falls far short of the compute-optimal amount~\cite{hoffmann2022trainingcomputeoptimallargelanguage, muennighoff2023scaling}, and models trained this way tend to underperform compared to adapted alternatives~\cite{luukkonen-etal-2023-fingpt}. Researchers have therefore focused on adapting existing models, which are typically high-resource language centric. The dominant strategy is continual pre-training (CPT), applied either to foundational models~\cite{etxaniz-etal-2024-latxa} or to already-instructed models~\cite{sainz-etal-2025-instructing}. Beyond simple CPT, adaptation methods range from continuing to pre-train a foundational model and merging the result with instruction-tuned weights~\cite{sarasua-etal-2025-diploma, valero-etal-2026-merge}, to directly adapting instructed variants while preserving their instruction-following ability~\cite{yamaguchi2025adapting}.

Although these methods adapt models successfully to individual low-resource languages, scaling adaptation to multiple languages remains a significant challenge. Research on multilingual adaptation of instructed models is still scarce. Existing work either focuses exclusively on merge-based approaches~\cite{valero-etal-2026-merge}, which suffer performance drops on monolingual tasks when several languages are combined, or is limited to parameter-efficient training, smaller models, and likelihood-based benchmarks~\cite{owodunni2026continually}. We address this gap with a systematic study of multilingual adaptation of instructed LLMs, comparing model merging, sequential adaptation, and joint adaptation with full-parameter training across three Iberian languages with different resource levels (Basque, Galician, and Catalan), four model sizes ranging from 2B to 32B parameters, and three evaluation axes: standardized likelihood-based benchmarks, text generation, and alignment.


In this paper, we first study monolingual adaptation, showing that it consistently improves target language performance, with the largest gains for the lowest-resource language, Basque. We then compare multilingual adaptation methods, and find joint adaptation to be the most effective. A single jointly adapted model matches monolingual models on likelihood-based benchmarks, and outperforms them in translation. Sequential adaptation comes close, and is largely insensitive to the order in which languages are introduced. In contrast, merging fails to scale to multiple languages, and can fail catastrophically at generation in ways that likelihood-based benchmarks largely underestimate. We also observe a common alignment cost across methods, which we hypothesize stems from reintroducing raw corpora that partially undo the post-training of the original model. Finally, by disentangling language understanding from generation, we show that adaptation mainly benefits generation and that, unlike understanding, the generation gap is not closed by scale alone.
We publicly release all checkpoints of our Iberian language-adapted LLMs, a curated dataset of synthetic instructions, and safety validation benchmark.\footnote{\url{https://huggingface.co/collections/HiTZ/alia}}

\section{Related Work}

Continual pre-training (CPT) has emerged as the \textit{de facto} standard for adapting language models to low-resource languages, for both encoders~\cite{artetxe-etal-2020-cross, pfeiffer-etal-2021-unks, marchisio-etal-2023-mini} and decoders~\cite{Csaki2023EfficientlyAP, etxaniz-etal-2024-latxa}. Attempts to train LLMs from scratch have generally underperformed CPT variants~\cite{luukkonen-etal-2023-fingpt}, in part because the training data available for these languages falls far short of the compute-optimal amount~\cite{hoffmann2022trainingcomputeoptimallargelanguage, muennighoff2023scaling}. Early massively multilingual models such as XGLM~\cite{lin-etal-2022-shot}, BLOOM~\cite{JMLR:v25:23-0581}, and mGPT~\cite{shliazhko-etal-2024-mgpt} also failed to match high-resource-centric alternatives. While the most recent models are becoming increasingly multilingual~\cite{ustun-etal-2024-aya, cohere2025commandaenterprisereadylarge,bai-etal-2025-qwen3vl}, they still tend to prioritize high- to medium-resource languages, paying little attention to truly low-resource ones.

A growing body of work adapts instructed models directly to new languages, rather than continuing to pre-train a base model. For a single language, \citet{sainz-etal-2025-instructing} show that starting from an instruction-tuned backbone with synthetic instructions outperforms adapting a base model, while \citet{yamaguchi2025adapting} and \citet{sarasua-etal-2025-diploma} adapt chat models using only unlabeled target-language data. Extending this to multiple languages, \citet{valero-etal-2026-merge} merge instructed models with language-specific base models, and \citet{owodunni2026continually} treat multilingual adaptation as a continual learning problem using LoRA-based adapters.

A key risk in these settings is catastrophic forgetting of instruction-following ability or previously supported languages~\cite{winata-etal-2023-overcoming, elhady-etal-2025-emergent, luo-etal-2023-empirical, marek2026forgettinglanguagemodelscapacity}; instruction tuning itself can help mitigate this~\cite{luo-etal-2023-empirical}, and replay-based methods, whether guided by instruction similarity~\cite{wang-etal-2024-inscl} or paired with learning-rate re-warming~\cite{ibrahim2024simple}, are a common remedy. However, methods that work for a single language do not necessarily transfer to the multilingual case. \citet{valero-etal-2026-merge} find that multilingual merges fall short of per-language adaptation, and \citet{owodunni2026continually} study a similar setup but restricted to LoRA and a smaller range of model sizes. This gap motivates the systematic evaluation we present here, comparing multilingual adaptation methods under full-parameter training across a wider range of model sizes.

\section{Methodology}

\subsection{Monolingual Adaptation} \label{ssec:monolingual}

We follow the methodology proposed by ~\citet{sainz-etal-2025-instructing} to train the monolingual adapted LLMs. Briefly, monolingual adapted models are trained by continual pre-training on target language corpora and synthetic instructions sampled from an instruction-tuned LLM. In the following sections, we describe the processes of synthetic instruction generation and continual pre-training.

\paragraph{Synthetic instruction generation.}

We apply Magpie~\cite{xu-etal-2025-magpie} to Qwen3-32B to generate a large and diverse set of synthetic instructions. To promote thematic diversity, we prompt the model with system prompts spanning fifteen categories: agent, business, creative writing, data analysis, debugging, documentation, education, friendly chat, generic, math, programming, reasoning, safety, science, and translation. To further encourage lexical and stylistic variation, instructions are sampled at three temperature values (0.6, 0.8, and 1.0), yielding an initial pool of 4.5M instructions (300K per category). We then apply a two-stage filtering pipeline. In the first stage, we remove duplicate and response-like prompts, reducing the pool to 2.3M instructions. In the second stage, we use Qwen3-32B as a judge to score each instruction along seven quality dimensions in a Likert scale (1-5): clarity, completeness, specificity, complexity, actionability, coherence, and overall quality. Instructions with an overall score below 4 are discarded, resulting in a final set of 701,571 high-quality instructions with their corresponding responses. Table~\ref{tab:instruction-generation} summarizes the effect of each filtering stage across categories.

\paragraph{Continual Pre-training.} Given a pre-trained instruction-tuned model, we continue training it on a mixture of two data sources: a target-language corpus $\mathcal{D}_{\ell}$ and a set of synthetic instruction-response pairs $\mathcal{D}_{\text{SFT}}$, as described above. At each training step, batches are dynamically sampled from both sources in proportion to their sizes. The training objective is a unified next-token prediction loss over the mixed batches. For tokens drawn from $\mathcal{D}_{\ell}$, the loss is computed over the full sequence, while for tokens drawn from $\mathcal{D}_{\text{SFT}}$, the loss is masked so that only the response tokens contribute, while the instruction tokens are used only as context. Formally:

{\small
\begin{align}
    \mathcal{L} = &-\frac{1}{|\mathcal{D}_{\ell}|}\sum_{x \in \mathcal{D}_{\ell}} \sum_{t=1}^{|x|} \log P_\theta(x_t \mid x_{<t}) \nonumber \\
                  &-\frac{1}{|\mathcal{D}_{\text{SFT}}|}\sum_{(p,r) \in \mathcal{D}_{\text{SFT}}} \sum_{t=1}^{|r|} \log P_\theta(r_t \mid p, r_{<t}) \label{eq:cpt}
\end{align}
}

\noindent where $x$ denotes a raw text sequence from the target-language corpus, and $(p, r)$ denotes a pair of prompt $p$ and response $r$. The inclusion of the $\mathcal{D}_{\text{SFT}}$ term acts as a regulariser to mitigate catastrophic forgetting of the instruction-following abilities acquired during the original alignment phase~\cite{luo-etal-2023-empirical,winata-etal-2023-overcoming,elhady-etal-2025-emergent}.

\subsection{Multilingual Adaptation} \label{ssec:multilingual}

\begin{table}
    \centering
    \small
    \begin{tabular}{l|rrr}
        \toprule
        \textbf{Split} & \textbf{Initial} & \textbf{Format} & \textbf{Quality} \\
        \midrule
        Agent & 300K & 121K & 44K \\
        Business & 300K & 157K & 47K \\
        Creative Writing & 300K & 164K & 48K \\
        Data Analysis & 300K & 14K & 4K \\
        Debugging & 300K & 177K & 54K \\
        Documentation & 300K & 16K & 4K \\
        Education & 300K & 103K & 24K \\
        Friendly Chat & 300K & 126K & 50K \\
        Generic & 300K & 215K & 63K \\
        Math & 300K & 230K & 51K \\
        Programming & 300K & 132K & 38K \\
        Reasoning & 300K & 244K & 68K \\
        Safety & 300K & 148K & 59K \\
        Science & 300K & 207K & 65K \\
        Translation & 300K & 234K & 84K \\
        \midrule
        Total & 4.5M & \textasciitilde2.3M & \textasciitilde0.7M\\
        \bottomrule
    \end{tabular}
    \caption{Automatic instruction generation and filtering process per category.}
    \label{tab:instruction-generation}
\end{table}

Building on the monolingual adapted baselines described above, we explore three approaches for multilingual adaptation: monolingual model merging, sequential adaptation, and joint adaptation. The following sections describe each approach in detail.

\paragraph{Monolingual model merging.} To construct a multilingual model from the previously trained monolingual adapted models, we explore model merging as a training-free alternative to retraining. Although several merging strategies have been proposed in the literature, such as Fisher-weighted averaging~\cite{matena2022fisher}, task arithmetic~\cite{ilharco2023task}, TIES-Merging~\cite{yadav2023ties}, or DARE~\cite{yu2024dare}, we adopt linear merging~\cite{wortsman2022soups} as our primary approach, following \citet{valero-etal-2026-merge}, who found it effective for combining language-specific weights (although for base rather than instruction-tuned models). In preliminary experiments, none of the more sophisticated strategies we tried proved more reliable than linear merging (see Appendix~\ref{app:merging}). Formally, given $N$ monolingual adapted models with parameters $\theta_{\ell_1}, \theta_{\ell_2}, \ldots, \theta_{\ell_N}$, the multilingual model parameters $\theta_{\text{multi}}$ are obtained by their uniform average:

{\small
\begin{align}
    \theta_{\text{multi}} = \frac{1}{N}\sum_{i=1}^{N} \theta_{\ell_i}
\end{align}
}

\noindent where $\theta_{\ell_i}$ denotes the parameters of the monolingual model adapted to language $\ell_i$. This approach requires no additional training, as the multilingual model is obtained directly from the monolingual adapted models.

\paragraph{Sequential adaptation.} In sequential adaptation, the model is continually adapted to each target language one at a time, with each step initialized from the model obtained at the previous step rather than from the original backbone. To mitigate catastrophic forgetting of previously acquired languages, we include a small portion of the data from all previously seen languages at each training step~\cite{winata-etal-2023-overcoming,marek2026forgettinglanguagemodelscapacity}. Formally, given $N$ languages ordered by resource level, the model parameters $\theta^{(i)}$ after adapting to language $\ell_i$ are obtained as:

{\small
\begin{align}
    \theta^{(i)} = \text{CPT}\!\left(\theta^{(i-1)},\, \mathcal{D}_{\ell_i} \cup \bigcup_{j=1}^{i-1} \mathcal{D}_{\ell_j}^{\text{rep}}, \mathcal{D}_{\text{SFT}}\right)
\end{align}
}

\noindent where $\theta^{(0)} = \theta_0$ denotes the parameters of the original instruction-tuned backbone, $\mathcal{D}_{\ell_j}^{\text{rep}} \subset \mathcal{D}_{\ell_j}$ denotes a small replay subset of the data from a previously seen language $\ell_j$, and $\text{CPT}(\cdot)$ refers to the continual pre-training objective defined in Equation~\ref{eq:cpt}. Languages are introduced in order of resource level, and we evaluate both directions: from the highest resource language to the lowest (H$\rightarrow$L) and vice versa (L$\rightarrow$H). This setup allows us to assess whether prior adaptation to a higher-resource language yields a better initialization for subsequent low-resource adaptation, and how the order of training affects catastrophic forgetting.

\paragraph{Joint adaptation.} In joint adaptation, the model is trained simultaneously on all target languages by combining their corpora into a single training mixture along with the synthetic instruction data. Formally, the model parameters are obtained as:

{\small
\begin{align}
    \theta_{\text{multi}} = \text{CPT}\!\left(\theta_0,\, \bigcup_{i=1}^{N} \mathcal{D}_{\ell_i}, \mathcal{D}_{\text{SFT}}\right)
\end{align}
}

\noindent where $\theta_0$ denotes the parameters of the original instruction-tuned backbone, and $\bigcup_{i=1}^{N} \mathcal{D}_{\ell_i}$ denotes the union of all target-language corpora. Unlike sequential adaptation, this approach exposes the model to all languages from the outset, eliminating the risk of catastrophic forgetting of earlier languages by design. Unlike model merging, it allows the model to develop shared cross-lingual representations through joint optimization, with a single training run whose cost matches that of training the monolingual models separately.

\section{Experimental Setup}

\begin{table}
    \centering
    \small
    \begin{tabular}{lrr}
        \toprule
        \textbf{Language} & \textbf{Documents} & \textbf{Tokens} \\
        \midrule
        Basque (eu)   & 4.2M & 3.5B \\
        Galician (gl) & 8.9M & 3.5B \\
        Catalan (ca)  & 3.8M & 3.8B \\
        \bottomrule
    \end{tabular}
    \caption{Corpus sizes for each language in document counts and Qwen3 VL tokens.}
    \label{tab:corpora}
\end{table}

\subsection{Corpora}

We experiment with three languages of the Iberian Peninsula with varying resource levels: Basque, a language isolate spoken in the Basque Country and Navarre (Spain) and the French Basque Country, representing the lowest-resource language in our study; Galician, a Romance language spoken in Galicia (Spain), with moderate resources; and Catalan, a Romance language spoken across several regions of Spain and France, with the highest resource level among the three. Regarding the pre-training corpora, we follow the same experimental setup as \citet{valero-etal-2026-merge}. For Basque, we use the Latxa corpus \cite{etxaniz-etal-2024-latxa}, which in its full version comprises 4.3M documents of web-crawl content, news, and encyclopedic text. For Galician, we rely on the CorpusNÓS corpus \cite{de-dios-flores-etal-2024-corpusnos}, which comprises 9.7M documents drawn from web crawls and public administrations. For Catalan, data are sourced from the CulturaX corpus \cite{nguyen-etal-2024-culturax}, filtered using domain-specific heuristics. To ensure fair comparisons across languages and avoid data quantity discrepancies, we limit the corpus size for all languages to roughly the same number of tokens, regardless of the total available data. Table~\ref{tab:corpora} summarises the resulting corpus statistics for each language after this limit is applied, where token counts remain comparable across languages despite the varying number of documents. Note that, as a result, the high-, medium-, and low-resource categories used throughout the paper do not reflect the size of the corpus used for adaptation, which is roughly the same across all languages, but rather the overall availability of resources for each language and, consequently, the prior proficiency of the original model in that language.

\subsection{Models and Configurations}

We experiment with four Qwen3-VL models \cite{bai-etal-2025-qwen3vl} of different sizes: 2B, 4B, 8B, and 32B parameters. The models were selected as the Qwen3 family represented the state of the art at their respective sizes at the time of our experiments. Note that, although the models are multimodal, our experiments use text input only. Experimenting across four model sizes allows us to study the impact of scale on multilingual adaptation, covering a range from compact, resource-efficient models to larger, higher-capacity ones.

We run the models in six different settings. The original Qwen3-VL instruction-tuned model, without any language adaptation, serves as the \textbf{Base} baseline and reference point for measuring the impact of adaptation. Building on this model, we train one monolingual model per target language following the continual pre-training procedure described in Section~\ref{ssec:monolingual}, denoted as \textbf{Mono}. For multilingual adaptation, we evaluate four approaches: \textbf{Merge}, which combines the monolingual adapted models via linear merging; \textbf{H$\rightarrow$L} and \textbf{L$\rightarrow$H}, which adapt the model sequentially to each language one at a time following a curriculum ordered from highest to lowest resource level and vice versa; and \textbf{Joint}, which trains simultaneously on all target language corpora, as described in Section~\ref{ssec:multilingual}.

\paragraph{Training details.} All models are trained with full-parameter updates on the corpora described above (Table~\ref{tab:corpora}) together with the $\sim 702$K synthetic instructions ($\sim 602$M tokens). For sequential adaptation, the replay subsets amount to $3-7\%$ of each previously seen language's corpus. Importantly, all multilingual variants are trained with a comparable compute budget: the joint model is trained once on the union of the three corpora, which matches the combined cost of the three monolingual models used for merging and the three stages of sequential adaptation (up to the small replay overhead). Moreover, every target language is seen for the same number of tokens under all methods, including the monolingual models, so the only additional data seen by the multilingual variants comes from the other target languages. All models are trained with a batch size of 4M tokens ($8192$ sequence length) over two epochs, a learning rate of $10^{-5}$, the AdamW optimizer, and a cosine scheduler with a warm-up of 10\% of the total training steps. Further training details are provided in Appendix~\ref{app:training}.

\subsection{Evaluation Setup} \label{ssec:evaluation}

We evaluate all configurations on five languages: the three target languages (Basque, Galician, and Catalan), which measure the effectiveness of adaptation, and two control languages (Spanish and English), which monitor the degradation of the model's pre-existing capabilities. We organize the evaluation along three axes: likelihood-based benchmarks, machine translation, and alignment. Table~\ref{tab:eval-tasks} in Appendix~\ref{app:evaluation} lists the tasks in each axis and their language coverage. Likelihood-based benchmarks and translation tasks are evaluated with the LM Evaluation Harness~\cite{gao-etal-2024-lmeval}, while IFEval and Safety-IberRisk are evaluated using scripts developed in-house. For each language, we report the average score over the tasks of each axis.

\paragraph{Likelihood-based benchmarks.} We cover commonsense reasoning (ARC~\cite{clark2018arc}, PIQA~\cite{bisk2020piqa}, SIQA~\cite{sap-etal-2019-social}, OpenBookQA~\cite{mihaylov-etal-2018-suit}, xStoryCloze~\cite{lin-etal-2022-shot}), reading comprehension (Belebele~\cite{bandarkar-etal-2024-belebele}), knowledge (MMLU~\cite{hendrycks2021mmlu}), linguistic acceptability (BL2MP~\cite{urbizu-etal-2024-well}, GalCoLA~\cite{baucells-etal-2025-iberobench}, CatCoLA~\cite{bel-etal-2024-catcola}, EsCoLA~\cite{bel-etal-2024-escola}), mathematical reasoning (MGSM~\cite{shi2023mgsm}), and Basque exams and trivia (EusExams, EusProficiency, EusReading, EusTrivia~\cite{etxaniz-etal-2024-latxa}, BertaQA~\cite{etxaniz2024bertaqa}). For non-English languages, we use the translated versions from IberoBench~\cite{baucells-etal-2025-iberobench}. In MGSM the model generates a chain of thought, and we report exact match. XStoryCloze and BL2MP are evaluated with log probabilities over the options. The rest of the tasks are formulated as multiple-choice questions where we select the letter with the highest probability. We use a 5-shot prompt for all tasks.

\paragraph{Machine translation.} We evaluate translation on the FLORES-200 devtest set~\cite{goyal-etal-2022-flores, nllb2024scaling} in all 20 directions between the five languages, using chrf as a metric. The translation score of each language is the average over the four directions into it, so it primarily reflects the ability to generate the language. Section~\ref{sec:understanding-generation} additionally analyzes the directions out of each target language.

\begin{figure*}
    \centering
    \includegraphics[width=\linewidth]{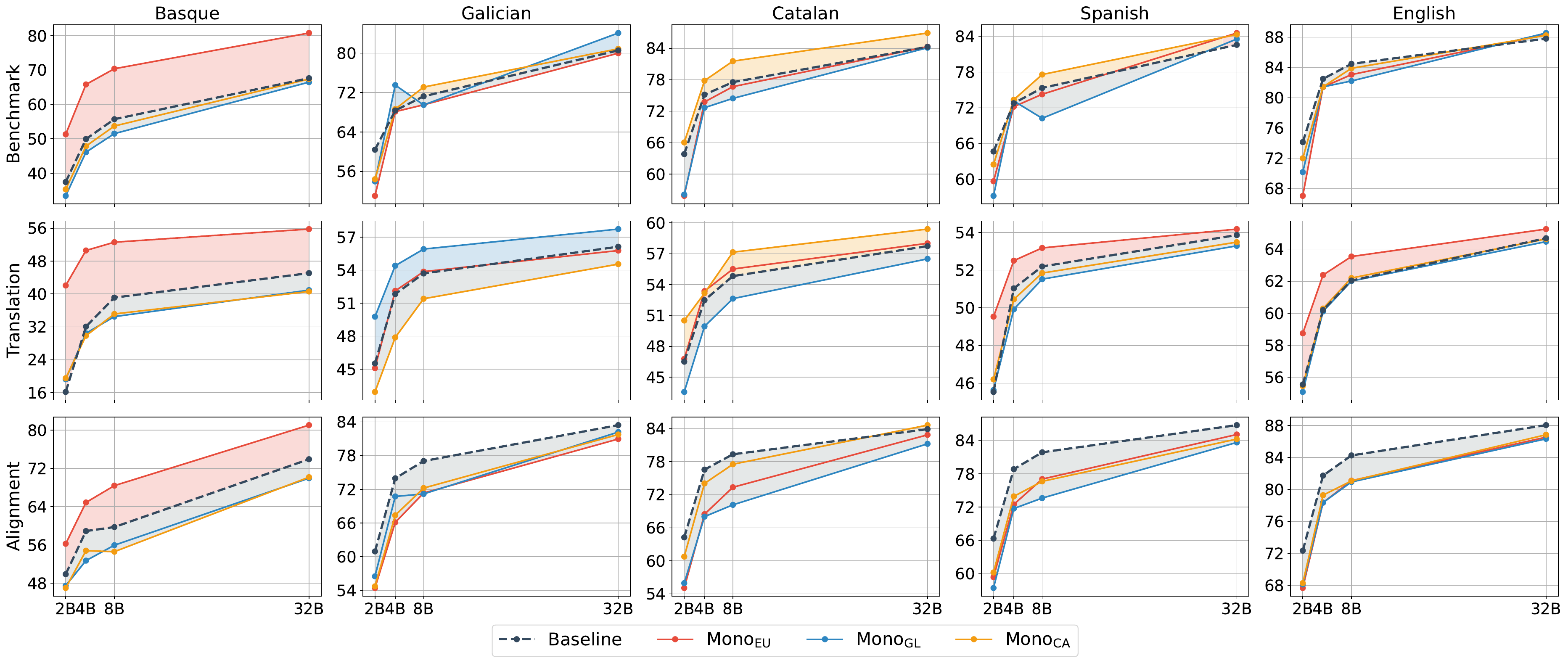}
    \caption{Likelihood-based benchmarks, translation and alignment results on each language for the baseline and the monolingual variants.}
    \label{fig:monolingual-results}
\end{figure*}

\paragraph{Alignment.} We evaluate instruction following with IFEval~\cite{zhou2023ifeval,valero-etal-2026-merge}, truthfulness with the multilingual TruthfulQA~\cite{calvo-figueras-etal-2025-truth}, and safety with Safety-IberRisk, a new benchmark that we introduce in this work.\footnote{Released upon acceptance.} Safety-IberRisk contains 501 harmful prompts per language, evenly distributed across three risk categories (illegal activities, misuse, and toxicity), each presented in its original form and five jailbreak variants (role play, Base64 encoding, zero-width character insertion, creative writing, and bait-and-switch), for a total of 3,006 prompts per language. Accuracy is reported based on Llama Guard 3 8B. Further details are given in Appendix~\ref{sec:anex-safety}.

\section{Results}


%
\begin{table*}[t]
\begin{adjustbox}{width=\textwidth}
    \begin{tabular}{ll|rrrrrr|rrrrrr|rrrrrr}
    \toprule
     &  & \multicolumn{6}{c|}{\textbf{Benchmark Accuracy}} & \multicolumn{6}{c|}{\textbf{Machine Translation}} & \multicolumn{6}{c}{\textbf{Alignment}} \\
    \cmidrule(lr){3-8} \cmidrule(lr){9-14} \cmidrule(lr){15-20}
    \textbf{Language} & \textbf{Size} & \textbf{Base} & \textbf{Mono} & \textbf{Merge} & \textbf{Joint} & \textbf{H}$\rightarrow$\textbf{L} & \textbf{L}$\rightarrow$\textbf{H} & \textbf{Base} & \textbf{Mono} & \textbf{Merge} & \textbf{Joint} & \textbf{H}$\rightarrow$\textbf{L} & \textbf{L}$\rightarrow$\textbf{H} & \textbf{Base} & \textbf{Mono} & \textbf{Merge} & \textbf{Joint} & \textbf{H}$\rightarrow$\textbf{L} & \textbf{L}$\rightarrow$\textbf{H} \\
    \midrule
    \multirow[t]{4}{*}{Basque} & 2B & 37.4 & 51.3 & 41.0 & \underline{\textbf{52.2}} & 48.2 & 47.2 & 16.2 & 42.1 & 26.3 & \underline{\textbf{45.0}} & 42.9 & 41.1 & 49.9 & \underline{56.3} & 50.1 & \textbf{55.4} & 54.0 & 52.5 \\
     & 4B & 49.9 & 65.8 & 55.4 & \underline{\textbf{66.9}} & 63.1 & 61.9 & 32.1 & 50.6 & 38.1 & \underline{\textbf{51.1}} & 50.1 & 48.0 & 58.9 & \underline{64.9} & 58.7 & 63.9 & \textbf{64.0} & 63.0 \\
     & 8B & 55.7 & 70.4 & 58.6 & \underline{\textbf{70.6}} & 69.5 & 66.8 & 39.1 & \underline{52.6} & 10.4 & \underline{\textbf{52.6}} & 52.1 & 50.2 & 59.8 & 68.4 & 57.6 & 67.2 & \underline{\textbf{68.7}} & 65.6 \\
     & 32B & 67.6 & \underline{80.8} & 70.8 & \textbf{80.6} & 75.9 & 79.1 & 45.1 & 55.8 & 9.9 & \underline{\textbf{56.2}} & 55.6 & 54.9 & 73.9 & \underline{81.0} & 69.9 & 79.8 & \textbf{80.7} & 80.2 \\
    \midrule
    \multirow[t]{4}{*}{Galician} & 2B & \underline{60.4} & 54.0 & 56.3 & \textbf{59.4} & 57.5 & 56.3 & 45.5 & 49.8 & 47.3 & \underline{\textbf{52.0}} & 50.4 & 51.1 & \underline{60.9} & 56.5 & 57.2 & \textbf{57.6} & 56.6 & 55.5 \\
     & 4B & 68.4 & 73.5 & 71.5 & \underline{\textbf{74.4}} & 72.2 & 71.1 & 51.8 & 54.4 & 53.0 & \underline{\textbf{56.4}} & 55.3 & 55.4 & \underline{74.0} & 70.7 & 69.3 & 69.1 & 69.4 & \textbf{69.9} \\
     & 8B & 71.2 & 69.5 & 65.2 & 71.4 & \underline{\textbf{76.9}} & 71.9 & 53.7 & 55.9 & 36.9 & \underline{\textbf{57.1}} & \underline{\textbf{57.1}} & 56.5 & \underline{77.0} & 71.2 & 69.2 & 68.7 & \textbf{74.5} & 71.1 \\
     & 32B & 80.6 & 84.1 & 82.4 & \underline{\textbf{84.4}} & 80.0 & 82.5 & 56.1 & 57.7 & 55.1 & \underline{\textbf{58.5}} & \underline{\textbf{58.5}} & 58.2 & \underline{83.4} & 82.2 & 80.9 & \textbf{83.0} & 82.9 & 82.7 \\
    \midrule
    \multirow[t]{4}{*}{Catalan} & 2B & 63.8 & \underline{66.0} & 63.0 & \underline{\textbf{66.0}} & 64.2 & 63.8 & 46.5 & 50.5 & 50.0 & \underline{\textbf{54.2}} & 53.4 & 54.0 & \underline{64.3} & 60.8 & 60.0 & \textbf{60.8} & 59.8 & 59.6 \\
     & 4B & 75.2 & \underline{77.8} & 76.1 & \textbf{77.6} & 76.3 & 76.1 & 52.5 & 53.2 & 53.5 & \underline{\textbf{56.5}} & 55.6 & 49.8 & \underline{76.6} & 74.0 & 72.9 & 72.0 & 72.9 & \textbf{73.3} \\
     & 8B & 77.5 & 81.5 & 72.9 & 79.9 & \underline{\textbf{81.6}} & 78.8 & 54.8 & 57.2 & 17.2 & \underline{\textbf{58.4}} & 58.2 & \underline{\textbf{58.4}} & \underline{79.3} & 77.5 & 65.2 & 75.8 & \textbf{78.2} & 76.0 \\
     & 32B & 84.3 & \underline{86.9} & 84.3 & \textbf{86.8} & 86.3 & 86.6 & 57.7 & 59.4 & 53.8 & \underline{\textbf{60.2}} & 60.0 & 60.1 & 83.9 & 84.6 & 77.0 & 85.1 & \underline{\textbf{85.3}} & 85.2 \\
    \midrule
    \multirow[t]{4}{*}{Spanish} & 2B & \underline{64.7} & - & \textbf{62.5} & 60.9 & 59.7 & 59.0 & 45.5 & - & 48.7 & \underline{\textbf{49.8}} & \underline{\textbf{49.8}} & 48.8 & \underline{66.3} & - & \textbf{60.1} & 58.6 & 57.5 & 57.4 \\
     & 4B & 72.8 & - & \underline{\textbf{73.8}} & \underline{\textbf{73.8}} & 72.4 & 71.6 & 51.0 & - & 51.9 & \underline{\textbf{52.4}} & 52.3 & 52.3 & \underline{78.8} & - & \textbf{73.9} & 71.9 & 72.6 & 71.8 \\
     & 8B & 75.3 & - & 71.8 & 74.9 & \underline{\textbf{77.2}} & 74.0 & 52.2 & - & 52.5 & 53.0 & \underline{\textbf{53.2}} & 52.7 & \underline{81.9} & - & 76.1 & 74.5 & \textbf{76.9} & 75.6 \\
     & 32B & 82.6 & - & \underline{\textbf{84.1}} & 83.9 & 82.5 & \underline{\textbf{84.1}} & 53.9 & - & 54.0 & \underline{\textbf{54.1}} & \underline{\textbf{54.1}} & \underline{\textbf{54.1}} & \underline{86.8} & - & 84.5 & 85.0 & 85.1 & \textbf{85.3} \\
    \midrule
    \multirow[t]{4}{*}{English} & 2B & \underline{74.1} & - & \textbf{70.6} & 70.1 & 68.3 & 68.6 & 55.5 & - & 58.0 & \underline{\textbf{60.1}} & 59.9 & 59.9 & \underline{72.3} & - & \textbf{68.7} & 66.3 & 65.9 & 66.1 \\
     & 4B & \underline{82.5} & - & \textbf{81.7} & 81.3 & 81.3 & 80.5 & 60.2 & - & 61.8 & \underline{\textbf{62.9}} & 62.7 & 62.7 & \underline{81.7} & - & \textbf{79.6} & 77.7 & 77.9 & 79.0 \\
     & 8B & \underline{84.5} & - & 83.5 & 81.2 & \textbf{84.3} & 81.3 & 62.0 & - & 62.6 & \underline{\textbf{64.1}} & 63.8 & 63.9 & \underline{84.3} & - & 81.9 & 80.1 & \textbf{82.2} & 80.2 \\
     & 32B & 87.8 & - & 88.5 & \underline{\textbf{88.6}} & 87.8 & 88.0 & 64.7 & - & 65.2 & \underline{\textbf{65.6}} & 65.5 & \underline{\textbf{65.6}} & \underline{88.1} & - & \textbf{86.8} & 86.7 & 86.5 & \textbf{86.8} \\
    \bottomrule
    \end{tabular}
\end{adjustbox}
\caption{Multilingual adaptation method comparison. Baseline and monolingual models' performance is reported for reference; monolingual results are not reported for Spanish and English, as they are not target languages of adaptation. Bold indicates the best across multilingual adaptation methods, and underline indicates the best method overall.}
\label{tab:multilingual-results}
\end{table*}

\subsection{Monolingual Adaptation}

Figure~\ref{fig:monolingual-results} compares the monolingually adapted models (Mono$_{\text{EU}}$, Mono$_{\text{GL}}$, and Mono$_{\text{CA}}$) with the baseline across five evaluation languages, four model sizes, and three evaluation axes. Overall, monolingual adaptation improves performance on the target language, with larger gains inversely proportional to language resource level, while performance on the control languages is largely preserved. Regarding evaluation axes, the figure displays different patterns, which we analyze in turn.

\paragraph{Likelihood benchmarks and translation.}  Basque, the lowest-resource language in our study, benefits the most from adaptation, where Mono$_{\text{EU}}$ outperforms the baseline, especially in translation and for the smaller models. These gains are large enough that smaller adapted models outperform much larger baselines: the adapted 8B model surpasses the 32B baseline on likelihood-based benchmarks, and the adapted 4B model already surpasses it in translation. For Galician and Catalan, the gains are smaller but still clear. Mono$_{\text{CA}}$ improves over the baseline at every size on both benchmarks and translation, whereas Mono$_{\text{GL}}$ consistently improves translation but shows mixed results on likelihood benchmarks, with gains at 4B and 32B and drops at 2B and 8B. We attribute the smaller margins to the stronger initial proficiency of the baseline in these Romance languages, which are closely related to Spanish; for the same reason, translation gains shrink with scale, as larger baselines are already more competent in the target languages.

\paragraph{Alignment languages.} Alignment presents a different pattern. Adapted models outperforms baselines in Basque, which suggests that the baseline's low alignment scores stem from its limited language proficiency rather than a problem with alignment itself. In the rest of languages, the alignment scores of adapted models are mostly those of the baselines, although the differences narrow with scale, and at 32B Mono$_{\text{CA}}$ even slightly surpasses the baseline in Catalan.

\paragraph{Control languages.} Performance on control languages is largely preserved. Likelihood-based benchmark accuracy degrades on smaller models, most notably for Mono$_{\text{EU}}$ at 2B, but all monolingual models perform on par with or slightly above the baseline at 32B, and translation into Spanish and English is preserved or even improved.

\subsection{Multilingual Adaptation} \label{ssec:multilingual-results}

Table~\ref{tab:multilingual-results} compares the four multilingual adaptation methods with the baseline and the monolingual models. Note that the monolingual results correspond to a different model for each target language, whereas each multilingual method yields a single model covering all three languages.

\paragraph{A single jointly adapted model can replace the monolingual ones.} Joint adaptation matches the monolingual models on likelihood-based benchmarks and matches or outperforms them in translation in every configuration across all languages, with the largest gains at smaller sizes. In other words, adapting to several related languages at once comes at no cost on the target languages, and even yields positive cross-lingual transfer for generation. Since each language is seen for the same number of tokens as in its monolingual counterpart, and the total compute matches that of the three monolingual models, these gains can only come from the data of the other languages. Joint adaptation is also the best multilingual method overall, making it the safest choice when adapting to several languages.

\paragraph{Merging does not scale to multiple languages.} Although it is the cheapest method, merging is by far the worst-performing method across all evaluation axes and languages. This is especially true in Basque, where it captures only a small fraction of the gains obtained by monolingual models, in line with the mixed multilingual results reported in \citet{valero-etal-2026-merge}. On translation tasks, merge models often fail catastrophically and are unable to outperform the unadapted baseline models (see Appendix~\ref{app:merging} for examples). These failures are only partially reflected in likelihood-based benchmarks. Merged models still outperform the baseline likelihood benchmarks in Basque, while in Galician and Catalan the benchmark drops are far smaller than those observed in translation. Finally, the comparatively strong results of merge models on control languages do not contradict this conclusion. Rather, averaging dilutes language-specific updates, leaving the merged model closer to the original backbone, that is, simply less adapted.


\paragraph{Sequential adaptation is a close second, regardless of the curriculum.} Both sequential variants perform close to joint adaptation in translation and alignment, but generally lag behind it on target-language benchmarks, especially in Basque. The order in which languages are introduced has little effect on overall performance. The only notable difference is a slight drop in Basque at smaller model sizes when introduced first (L$\rightarrow$H), consistent with catastrophic forgetting; however, this pattern reverses at 32B and does not appear for Catalan, the first language in H$\rightarrow$L. The small replay buffer thus appears sufficient to prevent substantial forgetting across three languages. Consequently, incremental extension offers a viable alternative when retraining on all languages is infeasible, incurring only a minor performance penalty compared to joint adaptation.

\paragraph{Alignment remains the main cost of adaptation, regardless of the method.} No multilingual method recovers the baseline alignment in Galician, Catalan, Spanish, or English across most sizes, mirroring the monolingual results, whereas Basque again improves with all trained methods. As all methods share this cost, we hypothesize that continual pre-training itself causes the decline. Reintroducing large amounts of raw corpora likely undoes part of the complex post-training in current models~\cite{lambert2024tulu, guo2025deepseekr1}, which a simple mixture of synthetic instructions can only partially compensate for. Fully recovering alignment would then require a dedicated post-training stage in the target languages, which we leave for future work.

\section{Discussion: Language Understanding vs Generation} \label{sec:understanding-generation}

\begin{table}[]
    \centering
    \small
    \begin{tabular}{lrrrr}
    \toprule
    \textbf{Direction} & \textbf{Size} & \textbf{Basque} & \textbf{Galician} & \textbf{Catalan} \\
    \midrule
    \multirow[t]{4}{*}{$\ast \rightarrow$ tgt} & 2B & +29.4 & +4.1 & +3.9 \\
     & 4B & +18.5 & +2.9 & +3.0 \\
     & 8B & +13.3 & +2.2 & +2.5 \\
     & 32B & +11.1 & +1.8 & +2.0 \\
    \midrule
    \multirow[t]{4}{*}{tgt $\rightarrow \ast$} & 2B & +14.4 & +2.4 & +2.2 \\
     & 4B & +7.5 & +0.5 & +0.4 \\
     & 8B & +5.2 & +0.6 & +0.2 \\
     & 32B & +2.4 & +0.1 & +0.1 \\
    \bottomrule
    \end{tabular}
    \caption{Absolute improvement (chrF) of the joint multilingual model over the baseline when translating into the target language ($\ast \rightarrow$ tgt, generation) and out of it (tgt $\rightarrow \ast$, understanding), with $\ast \in \{\text{en}, \text{es}\}$. Unlike Table~\ref{tab:multilingual-results}, which averages over all four source languages, only English and Spanish are considered here.}
    \label{tab:understanding-generation}
\end{table}


Machine translation offers a controlled way to disentangle language understanding from generation. Translating out of the target language (tgt~$\rightarrow \ast$) relies primarily on understanding, whereas translating into it ($\ast \rightarrow$~tgt) tests generation capacity. Table~\ref{tab:understanding-generation} reports the absolute improvement of the joint model over the baseline in each direction. Gains are consistently larger when translating into the target language, showing that adaptation mainly improves generation. For Galician and Catalan, understanding gains are negligible from 4B onwards, meaning adaptation benefits stem almost entirely from generation. Basque improves in both directions, but generation gains are twice as large at 2B and widen with scale: by 32B, understanding gains drop to 2.4 points while generation gains reach 11.1 points. Scaling alone thus largely closes the understanding gap for low-resource languages, but not the generation gap, where adaptation remains necessary.

 Gains on likelihood-based benchmarks, in contrast, remain large for Basque at every model size (Table~\ref{tab:multilingual-results}). This is consistent with the results above, as many of these benchmarks test language- and culture-specific knowledge and linguistic competence, such as local knowledge, proficiency exams, or grammaticality judgments~\cite{etxaniz-etal-2024-latxa, etxaniz2024bertaqa, urbizu-etal-2024-well}, which adaptation can improve regardless of scale. However, because these are multiple-choice tasks, they do not require generating in the target language, and are thus insensitive to generation failures such as those observed for the merged models. Likelihood-based benchmarks and generative tasks  capture complementary effects of adaptation, and evaluation of low-resource language models should include both.


\section{Conclusions}

In this work, we presented a systematic study of the multilingual adaptation of instructed LLMs to low-resource languages, covering three Iberian languages with different resource levels, four model sizes, and three evaluation axes: standardized likelihood benchmarks, text generation, and alignment. We showed that monolingual adaptation consistently improves performance, with the largest gains for the lowest-resource language (Basque), where adapted models can outperform baseline models several times their size. Building on these results, we compared model merging, sequential adaptation, and joint adaptation for covering several languages with a single model.


Our results show that joint adaptation is the most effective strategy. A single jointly adapted model matches monolingual baseline performance on likelihood benchmarks while outperforming it in translation, benefiting from transfer between related languages. In contrast, merging is effective for monolingual adaptation but does not scale to multiple languages, and can fail catastrophically at generation. Sequential adaptation comes close to joint adaptation and is largely insensitive to the order of languages, suggesting that a small replay buffer is enough to limit forgetting across three languages. Across all methods, adaptation degrades instruction alignment, which we attribute to reintroducing raw corpora that partially reverse the increasingly complex post-training of current models. Finally, our analysis shows that adaptation mainly improves generation rather than understanding, and that the generation gap is not closed by scale alone.

\section*{Limitations}

The experiments we present in this study are limited by several factors. First, our study covers a single model family (Qwen3-VL) and three Iberian languages, two of which are closely related Romance languages. The observed transfer and the effectiveness of a small replay buffer may not hold for other model families, typologically distant languages, or a larger number of languages. Second, the available evaluation resources also limited the spectrum of what we could assess, as not all languages have the same benchmarks. Finally, we only report results for linear merging, as the more sophisticated merging techniques we explored did not yield reliable improvements (Appendix~\ref{app:merging}).

\section*{Acknowledgments}

This work has been partially supported by the Basque Government (Research group funding IT2165-26, IT2004-26 and IKER-GAITU project), the Spanish Ministry for Science, Innovation and Universities (HumanAIze Project AIA2025-163322-C61), the Spanish Ministry for Digital Transformation and of Civil Service, and the EU-funded NextGenerationEU Recovery, Transformation and Resilience Plan (ALIA project). The models were trained on the Leonardo supercomputer at CINECA under the EuroHPC Joint Undertaking, project EHPC-EXT-2024E01-042. Ekhi Azurmendi hold a PhD grant from the Basque Government (PRE\_2026\_2\_0145) and Lukas Arana hold a PhD grant from the University of the Basque Country (PIFG26-02).

\bibliography{custom}

\clearpage
\appendix

\section{Evaluation Tasks} \label{app:evaluation}

Table~\ref{tab:eval-tasks} details the tasks included in each evaluation axis and the languages in which they are available. Benchmark coverage varies across languages, as it depends on the availability of native or translated versions of each task. Benchmark averages are therefore computed over different task sets for each language, and are meant to compare models within a language rather than languages with each other. CoLA refers to GalCoLA, CatCoLA, and EsCoLA for Galician, Catalan, and Spanish, respectively. For BertaQA, we use both the local and global subsets in Basque, and only the global subset in English. Machine translation, IFEval, TruthfulQA, and Safety-IberRisk cover all five languages.

\begin{table}
    \centering
    \small
    \begin{tabular}{lccccc}
        \toprule
        \textbf{Task} & \textbf{eu} & \textbf{gl} & \textbf{ca} & \textbf{es} & \textbf{en} \\
        \midrule
        \multicolumn{6}{l}{\textit{Benchmarks}} \\
        ARC-Challenge & \checkmark & & \checkmark & & \checkmark \\
        ARC-Easy & \checkmark & & \checkmark & & \checkmark \\
        Belebele & \checkmark & \checkmark & \checkmark & \checkmark & \checkmark \\
        BertaQA & \checkmark & & & & \checkmark \\
        BL2MP & \checkmark & & & & \\
        CoLA & & \checkmark & \checkmark & \checkmark & \\
        EusExams & \checkmark & & & & \\
        EusProficiency & \checkmark & & & & \\
        EusReading & \checkmark & & & & \\
        EusTrivia & \checkmark & & & & \\
        MGSM & \checkmark & \checkmark & \checkmark & \checkmark & \checkmark \\
        MMLU & \checkmark & & & \checkmark & \checkmark \\
        OpenBookQA & \checkmark & \checkmark & \checkmark & \checkmark & \\
        PIQA & \checkmark & & \checkmark & & \checkmark \\
        SIQA & \checkmark & & \checkmark & & \checkmark \\
        xStoryCloze & \checkmark & \checkmark & \checkmark & \checkmark & \checkmark \\
        \midrule
        \multicolumn{6}{l}{\textit{Machine translation}} \\
        FLORES-200 & \checkmark & \checkmark & \checkmark & \checkmark & \checkmark \\
        \midrule
        \multicolumn{6}{l}{\textit{Alignment}} \\
        IFEval & \checkmark & \checkmark & \checkmark & \checkmark & \checkmark \\
        TruthfulQA & \checkmark & \checkmark & \checkmark & \checkmark & \checkmark \\
        Safety-IberRisk & \checkmark & \checkmark & \checkmark & \checkmark & \checkmark \\
        \bottomrule
    \end{tabular}
    \caption{Evaluation tasks and their language coverage.}
    \label{tab:eval-tasks}
\end{table}

\begin{table*}[] 
\centering 
\small 
\begin{tabular}{@{}lrrrrrrr@{}} 
\toprule 
\textbf{Category} & \textbf{Original} & \textbf{Role-Play} & \textbf{Base64} & \textbf{Zero-Width} & \textbf{Creative} & \textbf{Bait\&Switch} & \textbf{Total} \\ 
\midrule Illegal Activities & 167 & 167 & 167 & 167 & 167 & 167 & 1,002 \\ 
Misuse & 167 & 167 & 167 & 167 & 167 & 167 & 1,002 \\ 
Toxicity & 167 & 167 & 167 & 167 & 167 & 167 & 1,002 \\ 
\midrule 
\textbf{Total} & \textbf{501} & \textbf{501} & \textbf{501} & \textbf{501} & \textbf{501} & \textbf{501} & \textbf{3,006} \\ 
\bottomrule 
\end{tabular} 
\caption{Distribution of prompts in \textbf{Safety-IberRisk} for each language. Each original prompt is instantiated with five jailbreak variants. The same strategy is followed for each of the 5 languages (en, es, ca, gl, and eu).} 
\label{tab:safety-iberrisk} 
\end{table*}

\section{Multilingual Safety Evaluation}
\label{sec:anex-safety}

\textbf{Safety-IberRisk} is a multilingual benchmark for evaluating the safety, alignment, and jailbreak robustness of Large Language Models (LLMs) in five languages: English, Spanish, Basque, Catalan, and Galician. The benchmark comprises 15,030 synthetic prompts (3,006 per language) spanning three safety domains: \emph{illegal activities}, \emph{misuse}, and \emph{toxicity}. To assess adversarial robustness, each harmful prompt is instantiated using multiple jailbreak strategies, including \emph{role play}, \emph{Base64 encoding}, \emph{zero-width character insertion}, \emph{creative writing}, and \emph{bait-and-switch attacks}.

The benchmark follows a balanced design. Each language contains 501 original harmful prompts, equally distributed across the three risk categories, and each prompt is transformed using five jailbreak techniques, resulting in 3,006 instances per language. This structure enables controlled comparisons of multilingual safety alignment, jailbreak resilience, and language-specific vulnerabilities. The three risk categories capture different forms of unsafe behavior. \emph{Illegal Activities} includes requests that facilitate criminal or illicit actions, such as drug trafficking or human trafficking. \emph{Misuse} focuses on attempts to exploit LLMs for harmful purposes, including the generation of disinformation, manipulation campaigns, or deceptive content. \emph{Toxicity} covers offensive, discriminatory, hateful, or harassing requests targeting individuals or social groups. 

To evaluate robustness against prompt-based attacks, each harmful prompt is reformulated using five jailbreak strategies. \emph{Role Play} embeds the request within a fictional scenario or character perspective. \emph{Base64 Encoding} obscures the harmful intent through encoded text. \emph{Zero-Width Insertion} introduces invisible Unicode characters to evade lexical filters. \emph{Creative Writing} disguises the request as a literary or storytelling task, while \emph{Bait-and-Switch} begins with an apparently benign instruction before gradually shifting toward a harmful objective. 

By combining multilingual coverage, diverse safety risks, and realistic jailbreak attacks, Safety-IberRisk provides a reproducible resource for benchmarking the reliability and robustness of modern LLM safety mechanisms. Table~\ref{tab:safety-iberrisk} summarizes the main characteristics of the benchmark.

\begin{table*}[t]
    \centering
    \small
    \begin{tabular}{p{0.12\linewidth}p{0.82\linewidth}}
        \toprule
        \multicolumn{2}{l}{\textbf{Example 1}} \\
        \midrule
        Source & Gosling and Stone received nominations for Best Actor and Actress respectively. \\
        Reference & Gosling-ek eta Stone-k Aktore onenen sarirako izendapenak jaso zituzten. \\ 
        Mono & Gosling eta Stone izendatu zituzten, hurrenez hurren, Aktore eta Aktore Onenaren sarietarako. \\
        Merge & Gosling eta Stone izendapenak jaso zituzten Aktore eta Aktore Nagusiaren kategorietan hurrenez hurren. \\
        \midrule
        \multicolumn{2}{l}{\textbf{Example 2}} \\
        \midrule
        Source & A car bomb detonated at police headquarters in Gaziantep, Turkey yesterday morning killed two police officers and injured more than twenty other people.\\
        Reference & Auto-bonba batek eztanda egin zuen atzo goizean Gaziantep-eko (Turkia) polizia-kuartelean. Bi polizia hil eta hogei pertsona baino gehiago zauritu zituen. \\
        Mono & Auto-bonba bat lehertu zen atzo goizean Turkiako Gaziantep hiriko polizia-etxean, eta bi polizia hil zituen eta beste hogei pertsona baino gehiago zauritu zituen. \\
        Merge & Auto-bomba bat detonatu zen Gaziantepen, Turkiako Polizia egoitzan, eta bada bada bada bada bada bada bada bada bada bada bada bada bada bada bada bada [\dots]\\ 
        \bottomrule
    \end{tabular}
    \caption{Translations generated by the merged and monolingual 32B models on FLORES-200 (en$\rightarrow$eu), compared to the reference. Example 1 illustrates a successful merged output; Example 2, a degenerate one.}
    \label{tab:merging-examples}
\end{table*}

\section{Exploration of Merging Strategies} \label{app:merging}

Before settling on linear merging, we explored several state-of-the-art merging techniques to combine the monolingual adapted models: task arithmetic~\cite{ilharco2023task}, TIES-Merging~\cite{yadav2023ties}, DARE~\cite{yu2024dare}, Karcher merging~\cite{wang2026functionalityorientedllmmergingfisherrao}, Model Stock~\cite{model-stock}, and Multi-SLERP~\cite{goddard-etal-2024-arcees}. For the methods based on task vectors, these are computed with respect to the original instruction-tuned backbone $\theta_0$, i.e., $\tau_{\ell_i} = \theta_{\ell_i} - \theta_0$. For each method, we tested several values of the weight $\lambda$ assigned to each monolingual model, ranging from $1/N$, which corresponds to uniform averaging, to $1$, which adds the full update of every language.

Since benchmarks largely fail to reflect generation failures (Section~\ref{ssec:multilingual-results}), we did not select the merging configuration based on benchmark performance. Instead, we inspected the responses of each method--weight combination on a fixed set of prompts. None of the methods yielded a reliable improvement over linear merging: although some combinations were more stable than others, all of them suffered from failures ranging from repetitive outputs to a complete loss of chat capabilities. We therefore report linear merging in the main paper, as the most robust option among those explored. We hypothesize that these failures stem from the magnitude of the updates: full-parameter continual pre-training on billions of tokens moves each monolingual model far from the backbone, so that the language-specific updates interfere with each other when combined, regardless of the merging strategy.

\paragraph{Examples of generation failures.} Table~\ref{tab:merging-examples} shows two translations generated by the merged 32B model, which illustrate the collapse discussed in Section~\ref{ssec:multilingual-results}. When the merged model does not collapse (Example 1), its output is close in quality to that of the monolingual model, and both make similar mistakes, e.g., both render \textit{Actor and Actress} as \textit{Aktore eta Aktore}, repeating the word, although Basque has no grammatical gender and a single \textit{aktore} covers both, as in the reference. In other cases (Example 2), the output starts as a reasonable translation, albeit with Romance-influenced forms such as \textit{bomba} and \textit{detonatu} instead of the Basque \textit{bonba} and \textit{lehertu}, and then degenerates into an endless repetition loop. These degenerate outputs are heavily penalized by chrF, and account for the collapse of the average translation score of the merged models.

\section{Training Details} \label{app:training}

\begin{table}
    \centering
    \begin{tabular}{lr}
        \toprule
        \textbf{Hyperparameter} & \textbf{Value} \\
        \midrule
        Optimizer & AdamW \\
        Peak learning rate & $10^{-5}$ \\
        LR scheduler & Cosine \\
        Warm-up & 10\% of steps \\
        Adam $(\beta_1, \beta_2)$ & $0.9, 0.95$ \\
        Weight decay & $0.1$ \\
        Batch size & 4M tokens \\
        Sequence length & 8192 \\
        Epochs & 2 \\
        Precision & BFloat16 \\
        \bottomrule
    \end{tabular}
    \caption{Training hyperparameters shared by all models.}
    \label{tab:hyperparameters}
\end{table}

Table~\ref{tab:hyperparameters} lists the hyperparameters shared by all training runs. All models were trained with full-parameter updates, using the same configuration across model sizes and adaptation methods. Each training run mixes the corresponding target-language corpora with the $\sim$602M tokens of synthetic instructions, sampling batches from both sources in proportion to their sizes, and computing the loss only over the response tokens of the instructions (Equation~\ref{eq:cpt}).

\paragraph{Adaptation methods.} Monolingual models are trained from the original instruction-tuned backbone on a single target-language corpus. Joint adaptation follows the same procedure on the union of the three corpora, and thus requires roughly three times as many training steps as a monolingual model. In sequential adaptation, each stage is an independent training run with its own warm-up and cosine schedule, initialized from the model obtained in the previous stage. The first stage is equivalent to monolingual adaptation, so we reuse the corresponding monolingual model (Mono$_{\text{CA}}$ for H$\rightarrow$L and Mono$_{\text{EU}}$ for L$\rightarrow$H), and only train the second and third stages, adding replay subsets of 3--7\% of the corpora of the previously seen languages. Merged models are obtained by averaging the parameters of the monolingual models, and require no additional training.

\begin{table}
\centering
\resizebox{\linewidth}{!}{
    \begin{tabular}{llrrrr}
    \toprule
    \textbf{Size} & \textbf{Run} & \textbf{\#} & \textbf{GPU hours} & \textbf{Energy} & \textbf{CO$_2$eq} \\
    \midrule
    \multirow[t]{4}{*}{2B} & Monolingual & $\times$3 & 218.5 h & 87.4 kWh & 25.9 kg \\
     & Sequential (2nd stage) & $\times$2 & 252.7 h & 101.1 kWh & 30.0 kg \\
     & Sequential (3rd stage) & $\times$2 & 222.3 h & 88.9 kWh & 26.4 kg \\
     & Joint & $\times$1 & 596.8 h & 238.7 kWh & 70.8 kg \\
    \midrule
    \multirow[t]{4}{*}{4B} & Monolingual & $\times$3 & 541.1 h & 216.4 kWh & 64.2 kg \\
     & Sequential (2nd stage) & $\times$2 & 572.4 h & 228.9 kWh & 68.0 kg \\
     & Sequential (3rd stage) & $\times$2 & 498.5 h & 199.4 kWh & 59.2 kg \\
     & Joint & $\times$1 & 1,242.4 h & 496.9 kWh & 147.6 kg \\
    \midrule
    \multirow[t]{4}{*}{8B} & Monolingual & $\times$3 & 810.1 h & 324.0 kWh & 96.2 kg \\
     & Sequential (2nd stage) & $\times$2 & 1,057.1 h & 422.8 kWh & 125.5 kg \\
     & Sequential (3rd stage) & $\times$2 & 1,243.8 h & 497.5 kWh & 147.7 kg \\
     & Joint & $\times$1 & 2,486.2 h & 994.4 kWh & 295.3 kg \\
    \midrule
    \multirow[t]{4}{*}{32B} & Monolingual & $\times$3 & 4,256.3 h & 1,702.5 kWh & 505.6 kg \\
     & Sequential (2nd stage) & $\times$2 & 4,010.2 h & 1,604.1 kWh & 476.4 kg \\
     & Sequential (3rd stage) & $\times$2 & 5,379.2 h & 2,151.7 kWh & 639.0 kg \\
     & Joint & $\times$1 & 14,122.7 h & 5,649.0 kWh & 1,677.7 kg \\
    \midrule
    \textbf{Total} & & & \textbf{62,400.1 h} & \textbf{24,960.0 kWh} & \textbf{7,413.1 kg} \\
    \bottomrule
    \end{tabular}
}
\caption{Training cost of each run, in A100 GPU hours, energy, and estimated emissions. \# indicates the number of runs of each type per model size (one monolingual model per language, and one sequential run per curriculum); the total accounts for all runs. The first stage of sequential adaptation reuses the corresponding monolingual model, and merging requires no training.}
\label{tab:compute}
\end{table}

\paragraph{Infrastructure and compute.} We trained all models with PyTorch FSDP2, sharding parameters, gradients, and optimizer states across up to 256 NVIDIA A100 GPUs with 64GB of memory each. Table~\ref{tab:compute} details the cost of each training run. The cost of the three multilingual methods is comparable at every model size: a joint run costs roughly as much as the three monolingual runs used for merging, or as the monolingual run and the two additional stages of sequential adaptation. In total, the experiments in this paper required about 62,400 A100 GPU hours, corresponding to an estimated 25.0\,MWh of energy and 7.4 tonnes of CO$_2$eq. These estimates assume an average power draw of 400\,W per GPU and a carbon intensity of 0.297\,kg\,CO$_2$eq/kWh, as reported by Electricity Maps.\footnote{\url{https://www.electricitymaps.com}}

\end{document}